\documentclass[11pt, a4paper]{article}

\usepackage[a4paper, margin=2.5cm]{geometry}
\usepackage[T1]{fontenc}
\usepackage{lmodern}
\usepackage[french, english]{babel}

\usepackage{xcolor}
\usepackage{enumitem}
\setlist[itemize]{label=--}
\usepackage{setspace}
\usepackage{fancyhdr}
\usepackage[colorlinks=true, linkcolor=primary, urlcolor=accent, citecolor=primary]{hyperref}

\definecolor{primary}{HTML}{1B365D}
\definecolor{accent}{HTML}{3B6978}
\definecolor{muted}{HTML}{555555}
\definecolor{rulecolor}{HTML}{CBD5E1}

\renewcommand{\headrulewidth}{0.4pt}
\renewcommand{\headrule}{\hbox to\headwidth{\color{rulecolor}\leaders\hrule height \headrulewidth\hfill}}
\begin{document}
\thispagestyle{plain}

{\footnotesize\sffamily\color{muted}
\textbf{Article accepted in:} Journal of Human and Society Sciences \hfill
Publication date: 11/10/2026
}

\vspace{0.35em}
\noindent{\color{primary}\rule{\linewidth}{1.5pt}}

\begin{flushleft}
{\LARGE\sffamily\bfseries\color{primary} Augmented Reality for Lexical Learning in French as a Foreign Language: The Textbook Story as a Support for Interactive Reading in the Second Year of Middle School\par}

\vspace{0.6em}
{\large\itshape\color{accent} La Réalité Augmentée au service de l'apprentissage lexical en FLE : le conte du manuel scolaire comme support de lecture interactive en 2\textsuperscript{e} année moyenne\par}
\end{flushleft}

\vspace{0.8em}

{\sffamily
\textbf{Soraya REFRAFI}\textsuperscript{1} \textit{(Language Sciences)} \quad \textbar{} \quad \textbf{Ismail BADACHE}\textsuperscript{2} \textit{(Computer Science)}
}

\vspace{0.4em}
{\small\color{muted}
\textsuperscript{1} LAIPD Laboratory, Mohamed Khider University of Biskra, Algeria.\\
Email: \href{mailto:s.refrafi@univ-biskra.dz}{s.refrafi@univ-biskra.dz} \hspace{0.6cm} \quad \textbar{} \quad ORCID: \url{https://orcid.org/0009-0002-2715-6219}\\[0.35em]
\textsuperscript{2} Aix-Marseille University, CNRS, LIS, Marseille, France.\\
Email: \href{mailto:ismail.badache@univ-amu.fr}{ismail.badache@univ-amu.fr} \quad \textbar{} \quad ORCID: \url{https://orcid.org/0000-0003-1868-1185}\\[0.35em]
\textbf{Corresponding author:} Soraya REFRAFI (\href{mailto:s.refrafi@univ-biskra.dz}{s.refrafi@univ-biskra.dz})
}

\vspace{0.1em}
\noindent{\color{rulecolor}\rule{\linewidth}{0.6pt}}

\begin{quote}
\small
{\sffamily\bfseries\color{primary} Abstract.}
This study examines the integration of augmented reality into the didactic use of a French textbook story for second-year middle school learners in Algeria, focusing on lexical learning. The \textit{Contarium} application combines audio narration, visual elements, and interactive activities based on \textit{The Little Boy and the Witch} (\textit{Le petit garçon et la sorcière}). The study combines a survey of 20 teachers with an experiment involving two learners. The findings indicate increased engagement and favorable signs regarding the comprehension and memorization of selected vocabulary. Augmented reality therefore appears to be a potential complement to the textbook when aligned with specific pedagogical objectives.

\vspace{0.2em}
{\sffamily\bfseries\color{accent} Keywords:} Augmented reality; French as a foreign language; storytelling; vocabulary; multimodality.
\end{quote}

\begin{quote}
\small
\selectlanguage{french}
{\sffamily\bfseries\color{primary} Résumé.}
Cette étude examine l'intégration de la réalité augmentée dans l'exploitation didactique d'un conte du manuel scolaire de français destiné aux élèves de deuxième année moyenne en Algérie, en mettant l'accent sur l'apprentissage lexical. L'application \textit{Contarium} combine une narration audio, des éléments visuels et des activités interactives autour du conte \textit{Le petit garçon et la sorcière}. L'étude repose sur une enquête menée auprès de 20 enseignants, complétée par une expérimentation impliquant deux apprenants. Les résultats mettent en évidence un engagement accru des apprenants ainsi que des signes encourageants concernant la compréhension et la mémorisation du vocabulaire ciblé. La réalité augmentée apparaît ainsi comme un complément pédagogique potentiel au manuel scolaire, à condition que son intégration soit guidée par des objectifs pédagogiques précis.

\vspace{0.2em}
{\sffamily\bfseries\color{accent} Mots-clés :} réalité augmentée ; FLE ; conte ; lexique ; multimodalité.
\selectlanguage{english}
\end{quote}

\vspace{0.4em}
\noindent{\color{primary}\rule{\linewidth}{1pt}}
\vspace{0.4em}

\section{Introduction}

The digital transformation of educational environments is gradually renewing modes of access to knowledge as well as forms of interaction among learners, teachers, and instructional materials. In language teaching and learning, this evolution is notably reflected in the introduction of multimedia resources, mobile applications, and interactive systems capable of complementing traditional pedagogical materials. Among these technologies, augmented reality (AR) occupies a distinctive position owing to its ability to superimpose digital elements onto the user's physical environment in real time. In his now-classic definition, \hyperlink{ref-azuma1997}{Azuma (1997)} characterizes augmented reality by the combination of the real and the virtual, real-time interactivity, and the spatial registration of virtual elements within the real environment.

The pedagogical value of this technology does not, however, lie solely in its innovative nature. The central question is rather that of its didactic function: to what extent can the affordances of AR be aligned with specific learning objectives? In the field of language education, this question is particularly relevant, since learning a foreign language requires the simultaneous mobilization of comprehension, production, memorization, and interaction skills. Research devoted to augmented reality in language teaching shows that it can be envisioned as a pedagogical tool capable of enriching language activities, particularly through the combination of visual, auditory, and interactive resources. \hyperlink{ref-krystalli2020}{Krystalli, Arvanitis, \& Panagiotidis (2020)}, for instance, examined the integration of AR in the teaching and learning of French as a Foreign Language (FFL) and its use for developing oral production.

This question becomes particularly compelling when it concerns lexical learning. Vocabulary constitutes an essential component of comprehension and communication in a foreign language. For a learner, encountering low-frequency or highly context-dependent lexical items can represent an obstacle to text comprehension. Within this framework, linking a word to a visual, auditory, or contextual representation can help make its meaning more accessible and support its memorization. Recent research on the use of AR in language learning reveals growing interest in its potential for lexical development, while emphasizing that its effects must be examined empirically rather than assumed solely on the basis of the technology's appeal.

In the Algerian context, the story (or tale) serves as a linguistic and didactic resource featured in school textbooks. This study focuses on \textit{Le petit garçon et la sorcière} (\textit{The Little Boy and the Witch}), taken from the second-year middle school textbook. Its narrative universe and vocabulary---including terms such as \textit{sorcière} (witch), \textit{baguette} (wand), \textit{ensorcelé} (bewitched), \textit{grotte} (cave), \textit{s'échapper} (to escape), and \textit{disparaître} (to disappear)---lend themselves to exploring the contributions of augmented reality to comprehension and lexical learning.

Choosing this material raises a question that goes beyond merely introducing a digital technology into the classroom: how can content already present in the textbook be pedagogically enriched without breaking away from the objectives and activities prescribed by it?

To address this issue, the \textit{Contarium} application enriches the story with audio, visual, and interactive resources while preserving the textbook's comprehension objectives. The study combines a survey of 20 teachers from the wilaya of Biskra with a pilot experiment conducted with two learners.

The study thus examines the potential of augmented reality to support lexical learning based on a textbook story. It relies on a questionnaire administered to 20 teachers in the wilaya of Biskra and on an exploratory experiment involving two learners, comparing traditional reading with reading mediated by \textit{Contarium}.

Based on these observations, our research problem can be formulated as follows: \textit{To what extent can the integration of augmented reality into a textbook story support lexical learning and renew reading practices in the FFL classroom among second-year middle school learners?}

This general research problem breaks down into three main questions:
\begin{itemize}
    \item What are the potential contributions of augmented reality in supporting the reading of a story in the FFL classroom?
    \item To what extent can the combination of text, image, sound, and interaction foster vocabulary comprehension and memorization?
    \item Under what conditions can an augmented reality application be meaningfully integrated into the textbook and existing teaching practices?
\end{itemize}

The objective of this study is therefore less to demonstrate that augmented reality is systematically superior to print material than to examine what it adds to existing resources, particularly in terms of vocabulary visualization, interactivity, reading engagement, and lexical reinvestment.

The scientific originality of this study lies in the articulation of three dimensions rarely brought together within a single didactic approach: the use of a story from the official school textbook, a focus on lexical learning in FFL, and the design of an augmented reading system adapted to the Algerian middle school context. Unlike approaches that view augmented reality primarily as a way to present vocabulary or enhance the attractiveness of activities, \textit{Contarium} is designed to extend an existing institutional resource by linking the stages of reading---before, during, and after---to audio, visual, and interactive resources oriented toward comprehension and lexical reinvestment. The study's contribution is therefore both didactic and methodological: it proposes a scenario for integrating augmented reality in service of specific lexical objectives and explores its implementation conditions through a teacher survey and a pilot experiment. Given the exploratory nature of the latter, this contribution pertains to the design and exploration of a contextualized device rather than to a demonstration of its effectiveness.

\section{The Story as a Support for Teaching and Learning Vocabulary in FFL}

\subsection{The Story as a Didactic Support in FFL}

The story is a particularly valuable resource in teaching and learning French as a Foreign Language, especially with young learners. Its narrative dimension, the presence of characters, the progression of events, and the construction of a fictional world offer numerous possibilities for linguistic and didactic exploitation. In the school setting, the story is therefore not reduced to a literary object intended to foster a taste for reading: it can also serve as a support for comprehension, expression, and lexical enrichment activities. Using narrative texts in the language classroom thus makes it possible to articulate linguistic, cultural, and communicative objectives while providing learners with a meaningful context for accessing the language (\hyperlink{ref-cuq2017}{Cuq \& Gruca, 2017}; \hyperlink{ref-puren1988}{Puren, 1988}).

This dimension is especially important for middle school learners. Understanding a narrative in a foreign language requires the learner to identify essential information in the text, establish relationships between events, and interpret the lexical items encountered in context. Vocabulary knowledge thus emerges as a key condition for accessing meaning. \hyperlink{ref-nation2001}{Nation (2001)} highlights the importance of lexical knowledge in foreign language text comprehension. In this study, lexical learning is explicitly positioned at the intersection of reading, comprehension, and the cognitive and affective dimensions of learning.

\subsection{Contextualizing Vocabulary in the Narrative}

From this perspective, the story offers a particular advantage because new lexical items can be interpreted from the narrative context. Words are not presented in isolation; they are embedded in a situation and associated with characters, actions, and events. This contextualization can facilitate meaning-making and enable learners to progressively build associations between the word form, its context, and the corresponding mental representation. Incidental vocabulary learning through reading thus represents an important pathway for lexical enrichment, even though its effectiveness depends notably on the frequency of encounters with words and the richness of the context (\hyperlink{ref-nation2001}{Nation, 2001}; \hyperlink{ref-webb2008}{Webb, 2008}).

\subsection{The Studied Story and Targeted Vocabulary}

The choice of this story is not incidental. Drawn from the official second-year middle school textbook, \textit{Le petit garçon et la sorcière} (\textit{The Little Boy and the Witch}) features a narrative structure well suited to multimodal pedagogical exploitation. The text also contains several lexical items that may require mediation for learners, including terms related to characters, settings, actions, and the fantastical world of the tale. Specifically, the study identifies words such as \textit{sorcière} (witch), \textit{baguette} (wand), \textit{ensorcelé} (bewitched), \textit{grotte} (cave), \textit{s'échapper} (to escape), \textit{transformer} (to transform), and \textit{disparaître} (to disappear).

The didactic challenge consists in moving beyond mere exposure to new words in order to foster their comprehension, memorization, and reuse. The system therefore combines narrative contextualization, multimodal supports, and lexical reinvestment activities (\hyperlink{ref-nation2001}{Nation, 2001}; \hyperlink{ref-schmitt2010}{Schmitt, 2010}).

\subsection{From Contextualization to Multimodality}

It is at this level that the use of multimodal supports can be of value. In the studied system, vocabulary is no longer presented solely through written text. It can be heard through narration, associated with an image or animation, and reinvested in an interactive activity. Shifting from one mode of representation to another can thus multiply the cues that help learners access meaning. This coordination of verbal and visual information can be linked to the principles of multimedia learning formulated by \hyperlink{ref-mayer2021}{Mayer (2021)}, according to which the organized combination of different modes of representation can support meaning construction.

Multimodality does not, however, guarantee better learning on its own. The coexistence of written text, audio narration, animated illustrations, and interactive features can increase cognitive load when these resources simultaneously compete for the learner's attention without directly contributing to comprehension. To mitigate this risk, their integration must serve a precise pedagogical function. In \textit{Contarium}, visual resources and lexical explanations are tied directly to the story, while comprehension and reinvestment activities are embedded within the reading pathway. The challenge is thus less about multiplying digital effects than about coordinating the various resources with the targeted lexical items and the objectives of the lesson.

\section{From Reading the Story to Augmented Reading}
\vspace{-0.19cm}
\subsection{From the Textbook to the Augmented Medium}

Augmented books alter modes of interaction with text by associating the narrative medium with digital resources (\hyperlink{ref-cheng2014}{Cheng \& Tsai, 2014}; \hyperlink{ref-cheng2017}{Cheng, 2017}). In \textit{Contarium}, this articulation takes the form of a reading pathway enriched with audio narration, animated illustrations, and lexical explanations.

\subsection{Interactivity in the Service of Lexical Learning}

Augmented reality can thus be viewed less as an autonomous technology than as a mediation between the learner and the pedagogical content. Transforming the medium nevertheless raises an essential question: does interactivity genuinely contribute to learning? The goal cannot be simply to make the story more spectacular or entertaining, but rather to determine to what extent the features offered by the technology can be directed toward specific pedagogical objectives. Along the same lines, \hyperlink{ref-badache2025}{Badache \& Colombo (2025)} show, in the context of educational robotics, that technology can play a mediating role between the learner and their environment, notably through situations grounded in interaction and pedagogical guidance.

Research on augmented reality in language learning similarly invites consideration of the technology's affordances in relation to the contexts, tasks, and pedagogical objectives with which they are associated. Indeed, the benefits of augmented reality largely depend on how its features are integrated into learning activities (\hyperlink{ref-parmaxi2020}{Parmaxi, 2020}; \hyperlink{ref-cai2022}{Cai et al., 2022}). In our case, the primary objective is lexical learning. The system therefore seeks to connect new words with multiple forms of representation: a learner encountering a word in the text can simultaneously or subsequently access its visual representation, hear its spoken form, and revisit it in a reinvestment activity. Linking augmented reality to lexical learning has notably been studied as a way to contextualize and make access to lexical items more interactive (\hyperlink{ref-godwin2016}{Godwin-Jones, 2016}; \hyperlink{ref-ibrahim2018}{Ibrahim et al., 2018}). The challenge is therefore to design an environment in which narrative context, multimodal representation, and pedagogical activity complement one another, so that technological interactivity effectively contributes to the construction and consolidation of learning.

\section{Research Methodology}
\vspace{-0.19cm}
\subsection{Participants and Study Context}
\vspace{-0.1cm}

The research was conducted in the context of teaching French as a Foreign Language in the second year of middle school in the wilaya of Biskra. It involves two groups of participants corresponding to two complementary phases of the study. First, a survey was administered to 20 French teachers working in several schools across the wilaya of Biskra. This survey aimed to gather their perceptions regarding the pedagogical use of stories, the difficulties encountered by learners, the use of digital tools, and the potential value of augmented reality. The responses reflect teachers' perceptions and self-reported practices; they are not based on classroom testing of the application.

The second phase consists of a pilot experiment conducted with two second-year middle school learners during a single two-hour session. Its purpose was to observe the conditions of use of \textit{Contarium} and the participants' reactions to the augmented reading of a textbook story.

Given the limited number of participants, the one-off duration of the intervention, and the absence of a measurement protocol capable of isolating the specific effect of each modality, this experiment does not aim to demonstrate the effectiveness of augmented reality or its superiority over print-based reading. Rather, it constitutes an initial exploration of the device's conditions of use and of the reactions observed in a specific pedagogical situation. The observations collected are treated as preliminary indicators intended to inform the design of a more comprehensive future study.
\vspace{-0.1cm}

\subsection{Data Collection Instruments}
\vspace{-0.1cm}

Two primary instruments were used. The first is a questionnaire designed for teachers. Comprising closed-ended and multiple-choice questions, it covers the use of textbook stories, learners' lexical difficulties, the use of digital materials, and perceptions of augmented reality as a tool capable of enriching lexical learning.

The second instrument consists of qualitative observation carried out during the experiment. It focused on three dimensions: learners' engagement in the activity, their comprehension of the narrative, and their interaction with the targeted vocabulary. Engagement was assessed through behaviors and reactions displayed during the session, particularly attention to the medium and responses to the available resources. Story comprehension was examined through answers to comprehension exercises taken from the textbook. Regarding vocabulary, observations focused on signs of recognition and understanding of the lexical items addressed during the activity. These observations were interpreted qualitatively and do not constitute standardized measures of performance or long-term retention.

\vspace{-0.1cm}
\subsection{Experimental Protocol}
\vspace{-0.1cm}

The experiment is based on an exploratory comparison of two reading modalities for the same story, \textit{Le petit garçon et la sorcière} (\textit{The Little Boy and the Witch}). The first learner worked from the print version of the story, while the second used its augmented version in the \textit{Contarium} application. Both conditions pursued the same comprehension and lexical acquisition objectives.

The augmented modality, however, provided additional resources: audio narration, animated illustrations, interactive elements, and lexical explanations. Both learners completed the same comprehension exercises from the textbook, with the questions integrated into the application for the augmented modality. The protocol thus made it possible to observe two ways of accessing the same narrative content while maintaining continuity in pedagogical objectives.

The pedagogical scenario for augmented reading was structured into three stages: before reading, during reading, and after reading. The reading phase combined the text with narration, visual elements, and lexical explanations, while the post-reading phase enabled comprehension checks and vocabulary reinvestment through interactive activities.

\subsection{Data Processing and Analysis}

Data from the questionnaire were analyzed descriptively using the frequencies and percentages obtained for each item. This analysis identifies the main trends regarding story reception, lexical difficulties, teachers' digital practices, and their perceptions of augmented reality.

Data from the experiment underwent a qualitative and descriptive analysis of the two reading modalities across three dimensions. Engagement was examined through behaviors and reactions observed during the session. Narrative comprehension was assessed via responses to the textbook questions. Finally, lexical appropriation was examined through observations of recognition and understanding of the targeted vocabulary items as they emerged during the activity. In the absence of standardized measures and pre-/post-intervention assessments, the analysis cannot quantify learning gains or establish long-term vocabulary retention.

\section{Results of the Teacher Survey}

\subsection{Difficulties in Story Reception}

The first finding concerns learners' appreciation of the stories included in the textbook. According to the surveyed teachers, 65\% of learners reportedly do not enjoy reading the stories offered in the textbook, compared to 35\% who do.

This result must naturally be interpreted as a teacher perception rather than a direct measure of students' attitudes. It is nevertheless noteworthy insofar as it reveals, from the perspective of the surveyed professionals, a gap between the presence of stories in the textbook and learners' actual engagement with them.

Among the teachers who believe their students do not enjoy these stories, 46.2\% cite a preference for other text types---particularly comic strips or videos---while 30.8\% mention a lack of illustrations and 23.1\% point to vocabulary difficulty.

These responses are particularly relevant to our research problem because they highlight two dimensions directly connected to the studied device: lexical difficulty and the need for visual and interactive mediation. They do not, however, lead to the conclusion that students reject the story as a literary genre; rather, they suggest that the ways in which it is presented and exploited may play a role in how learners engage with it.

\subsection{Lexical Difficulties in Comprehension}

This hypothesis is reinforced by responses concerning the obstacles encountered when reading stories. Lack of vocabulary ranks first, with 35\% of responses, ahead of lack of motivation (30\%) and text comprehension difficulties (20\%). Concentration difficulties account for 10\%, while other responses represent only 5\%.

These findings support the decision to center the device on lexical learning, which teachers identify as a major difficulty in reading stories.

The question of how well textbook stories support lexical development provides additional insight: 75\% of teachers consider that the stories included in textbooks are only partially suited to vocabulary development, whereas 15\% consider them well suited and 10\% deem them unsuitable.

This result does not mean that the textbook story is pedagogically inadequate. Rather, it suggests that the lexical potential of the material may require mediation or supplementary activities. It is precisely within this space that our device operates: the application does not seek to replace the story, but to provide resources that deepen its pedagogical exploitation.

\subsection{Existing Digital Practices}

The survey further shows that digital technology is not unfamiliar to the surveyed teachers' practices: 80\% report having already used digital tools in teaching FFL, compared to 20\% who have not.

This finding is important for situating the proposed innovation. The augmented reality application is not being introduced into a context where teachers are necessarily opposed to digital technologies; rather, it fits into an ongoing process of evolving teaching practices.

This trend is confirmed by the use of enriched materials to accompany story reading: 65\% of teachers report having already used audio, video, or visual resources, compared to 35\% who have never done so.

By contrast, activities associated with stories remain predominantly centered on reading and comprehension. Guided or sequential reading accounts for 60\% of responses, comprehension questions for 20\%, while written production and other activities each represent only 10\%.

\subsection{An Emerging Technology}

Augmented reality nevertheless remains a relatively unfamiliar technology in the educational context studied. Among the 20 teachers surveyed, 45\% report having heard of it in a pedagogical context, compared to 55\% who are unfamiliar with it from this perspective.

This result is crucial for interpreting the survey. Favorable responses toward AR cannot be viewed as reflecting extensive experience with the technology, since more than half of the respondents report not knowing it in an educational context.

It is therefore more appropriate to speak of representations and expectations regarding augmented reality, rather than an evaluation of its effects by teachers.

When asked about the possible contributions of augmented reading, teachers primarily cite memorization (55\%), followed by text comprehension (25\%) and motivation (20\%). None selected concentration as the primary contribution.

This ranking aligns directly with the objective of the system designed in this research. Indeed, the application links vocabulary to images, sounds, animations, and reinvestment activities. Its architecture notably incorporates a memory game allowing learners to match learned words with their visual representations.

\subsection{Conditional Pedagogical Acceptability}

Finally, the survey reveals an overall favorable attitude toward integrating an interactive application in the classroom: 70\% of teachers believe that such an application could be used as a complement to the lesson, while 30\% consider that its use would depend on certain conditions. No respondent explicitly opposed it.

These responses suggest potential acceptability of the application as a complement to classroom instruction. However, they reflect stated perceptions rather than an evaluation of its actual classroom use.

\section{Experiment: From Print Reading to Augmented Reading}

The experiment was conducted during a single two-hour session with two second-year middle school learners. Its aim was exploratory: to observe how \textit{Contarium} was used and to describe participants' reactions to two ways of working with the same story---one using the print version, and the other using the augmented version.

Observations focused on the attention displayed during the activity, reactions to interactive elements, answers to comprehension questions, and signs of recognition or memorization of the targeted vocabulary. Owing to the very small number of participants and the absence of standardized pre- and post-measures, these observations do not constitute a measure of learning gains. They should be interpreted as situated observations specific to this session.

The application, finalized on September 20, 2025, was designed to support learner engagement and learning through interactive reading in augmented reality. The experiment took place on September 21, 2025, from 10:00 a.m. to 12:00 p.m., at the Ibn El-Haythem Language Academy. It involved two second-year middle school learners, Lina and Maya, accompanied by their teacher.

The experiment contrasted traditional reading, using the print version of the story, with augmented reading, using the same story integrated into the application. Both conditions pursued the same comprehension and lexical acquisition objectives. However, the learner using augmented reality had access to additional resources: audio narration, animated illustrations, interactive features, and lexical explanations.

Observations made during the session reveal differences between the two modalities. The learner who used the application was described as particularly attentive, patient, and motivated; she followed the story scene by scene and showed curiosity toward the interactive elements.

At the lexical level, observations collected during the session suggest that the illustrations, animations, and explanations built into \textit{Contarium} may have supported the comprehension of certain words. Differences were also noted in the two learners' responses to the comprehension activities. However, in the absence of a pre-test, post-test, and delayed post-test, these observations do not allow us to measure lexical gains, establish long-term retention, or attribute the observed differences solely to the use of augmented reality.

This pilot experiment made it possible to describe the engagement observed in the learner who used \textit{Contarium}, as well as signs of recognition of certain words during the session. Nevertheless, the protocol does not allow these observations to be attributed solely to the application, given the multimodal resources provided and possible individual differences between the participants. These findings remain exploratory and do not demonstrate the pedagogical effectiveness of the device.

\section{Discussion}

\subsection{Augmented Reality and Lexical Learning}

The first point of discussion concerns the convergence between the focus of our research and trends observed in the international scientific literature. While augmented reality can be mobilized to develop various language skills, recent research shows that vocabulary is one of the primary areas of application for this technology.

The systematic review by \hyperlink{ref-schorr2024}{Schorr, Plecher, Eichhorn, \& Klinker (2024)}, covering 40 empirical studies published between 2016 and 2023, indeed shows that augmented reality is particularly used for vocabulary acquisition. The authors also highlight the importance of mobile devices and marker-based systems, as well as the value of contextualized learning.

\subsection{The Value of Multimodality in Accessing Lexical Meaning}

Observations made during the experiment suggest that combining text, image, sound, and animation can facilitate access to the meaning of certain lexical items.

This observation aligns with recent studies emphasizing the multimodal nature of augmented environments. Augmented reality makes it possible to present several types of information simultaneously or sequentially around the same content. In the case of lexical learning, this capability can foster the formation of links between the word, its context, its visual representation, and its spoken form.

\subsection{Motivation and Engagement: A Contribution to Consider with Caution}

The surveyed teachers identify motivation among the obstacles encountered during story reading and associate augmented reality with several features likely to make the activity more engaging. In the experiment, the learner using the application also displayed greater curiosity and engagement while reading.

These observations are consistent with part of the literature on AR in language learning. The meta-analysis by \hyperlink{ref-cai2022}{Cai, Pan, \& Liu (2022)}, based on 21 studies, reports a substantial overall effect on language gains and a more moderate effect on motivation. However, the authors emphasize that various factors---notably educational level and intervention duration---can moderate the observed effects.

In the studied system, this observed engagement is embedded within comprehension and lexical reinvestment activities, allowing it to be aligned with the targeted pedagogical objectives.

\subsection{Still Inconclusive Results}

\hyperlink{ref-belda2023}{Belda-Medina \& Marrahi-Gomez (2023)} investigated the effect of AR on vocabulary acquisition among 130 secondary school students divided into an experimental group and a control group. Their study showed strong interest and favorable perceptions toward the technology, yet the findings regarding improved lexical performance call for nuance regarding the assumption of AR's automatic superiority.

These results thus invite a cautious interpretation of the observations in the present study, whose methodological limitations are detailed in the following section.

\subsection{The Originality of the Device in the Algerian Context}

The specific contribution of \textit{Contarium} lies in translating these research directions into a pedagogical scenario anchored in a prescribed school resource. Rather than offering lexical content disconnected from the curriculum, the system enriches a textbook story through an organized articulation of narration, visualization of lexical items, comprehension, and reinvestment activities. This approach makes it possible to examine the concrete conditions for integrating augmented reality into an FFL reading sequence, taking into account textbook objectives and lexical needs identified in the studied context. The observations collected nonetheless remain preliminary indicators: they shed light on the possible uses of the device without establishing its effectiveness or superiority over print-based reading.

\section{Limitations and Perspectives}

Despite the encouraging observations obtained, several limitations must be taken into account.

The first relates to the size of the experimental sample. The participation of two learners allows for detailed qualitative observation, but it does not allow the results to be generalized. A future study should involve a larger sample and, ideally, multiple classes in order to compare different instructional modalities. The choice of this protocol therefore does not follow a logic of experimental validation of augmented reality's effectiveness, but rather an exploratory logic aimed at documenting the pedagogical possibilities of the device and identifying relevant variables for larger-scale future research.

The second limitation concerns the duration of the experiment and the absence of learning outcome measurements. A single session does not make it possible to determine whether observations regarding vocabulary reflect actual learning or whether such learning is retained over time. A subsequent study should incorporate a pre-test, a post-test, and a delayed post-test to measure potential lexical gains and vocabulary retention.

The third limitation pertains to the exploratory nature of the comparison between print and augmented media. Even though the story content and comprehension activities were kept identical, other variables may influence performance: familiarity with technology, the novelty effect, individual differences between learners, or the teacher's modes of guidance.

Finally, using augmented reality presupposes specific material and pedagogical conditions. Available equipment, technical mastery of the application, teacher training, and the availability of adequate digital infrastructure can all affect the feasibility of the system. These constraints should therefore not be treated as peripheral elements; they are an integral part of reflecting on the pedagogical integration of AR.

To this end, it would be worthwhile to examine teachers' perceptions after actual classroom use of the application. The current survey primarily measures their representations and expectations; future research could compare these representations with their real-world experience of using the tool.

\section{Conclusion}

The present study aimed to examine the potential of augmented reality in the pedagogical exploitation of a story from the second-year middle school French textbook, with particular attention to lexical learning.

These observations do not, however, permit claiming that augmented reality is intrinsically more effective than traditional print materials. The small sample size and limited duration of the experiment call for cautious interpretation. Rather, they allow augmented reality to be viewed as a mediating device capable of enriching an existing pedagogical resource when its integration responds to clearly defined learning objectives.

This study proposes a contextualized approach to augmented reading, combining a school textbook story with lexical learning in FFL in Algeria. It opens up didactic avenues that should be further explored through larger-scale experiments in order to evaluate the effects of the device on vocabulary acquisition.

Ultimately, in light of the research problem posed, augmented reality appears less as an alternative to the textbook than as an opportunity to enrich its uses. In the case studied, its value rests primarily on linking text, image, sound, and interaction around specific lexical objectives. This conclusion nevertheless remains circumscribed by the exploratory nature of the study and calls for validation with a larger sample and a more controlled experimental protocol.

\section*{References}
\addcontentsline{toc}{section}{References}

\begin{itemize}[label={}, leftmargin=1.5em, itemindent=-1.5em, itemsep=0.45em]
    \item \hypertarget{ref-azuma1997}{}Azuma, R. T. (1997). A survey of augmented reality. \textit{Presence: Teleoperators and Virtual Environments}, 6(4), 355--385. DOI: 10.1162/pres.1997.6.4.355.

    \item \hypertarget{ref-badache2025}{}Badache, I., \& Colombo, E. (2025). Repenser les pratiques d'enseignement et d'apprentissage par la robotique éducative : le cas du robot socio-émotionnel Buddy. \textit{Actes de l'atelier Intelligence Artificielle générative et ÉDUcation : Enjeux, Défis et Perspectives de Recherche (IA-ÉDU)}, CORIA-TALN-RJCRI-RECITAL 2025, Marseille, France, June 30--July 4, 2025, pp. 98--110.

    \item \hypertarget{ref-belda2023}{}Belda-Medina, J., \& Marrahi-Gomez, V. (2023). The impact of augmented reality (AR) on vocabulary acquisition and student motivation. \textit{Electronics}, 12(3), 749. DOI: 10.3390/electronics12030749.

    \item \hypertarget{ref-cai2022}{}Cai, Y., Pan, Z., \& Liu, M. (2022). Augmented reality technology in language learning: A meta-analysis. \textit{Journal of Computer Assisted Learning}, 38(4), 929--945. DOI: 10.1111/jcal.12661.

    \item \hypertarget{ref-cheng2017}{}Cheng, K.-H. (2017). Reading an augmented reality book: An exploration of learners' cognitive load, motivation, and attitudes. \textit{Australasian Journal of Educational Technology}, 33(4), 53--69. DOI: 10.14742/ajet.2820.

    \item \hypertarget{ref-cheng2014}{}Cheng, K.-H., \& Tsai, C.-C. (2014). Children and parents' reading of an augmented reality picture book: Analyses of behavioral patterns and cognitive attainment. \textit{Computers \& Education}, 72, 302--312. DOI: 10.1016/j.compedu.2013.12.003.

    \item \hypertarget{ref-cuq2017}{}Cuq, J.-P., \& Gruca, I. (2017). \textit{Cours de didactique du français langue étrangère et seconde} (4th ed.). Grenoble: Presses Universitaires de Grenoble.

    \item \hypertarget{ref-godwin2016}{}Godwin-Jones, R. (2016). Augmented reality and language learning: From annotated vocabulary to place-based mobile games. \textit{Language Learning \& Technology}, 20(3), 9--19. DOI: 10.64152/10125/44475.

    \item \hypertarget{ref-ibrahim2018}{}Ibrahim, A., Huynh, B., Downey, J., \& Höllerer, T. H. (2018). ARbis Pictus: A study of vocabulary learning with augmented reality. \textit{IEEE Transactions on Visualization and Computer Graphics}. DOI: 10.1109/TVCG.2018.2868568.

    \item \hypertarget{ref-krystalli2020}{}Krystalli, P., Arvanitis, P., \& Panagiotidis, P. (2020). Réalité Augmentée et développement des compétences langagières à l'oral : enjeux et perspectives. \textit{Langues \& Cultures}, 1(2), 99--112.

    \item \hypertarget{ref-mayer2021}{}Mayer, R. E. (2021). \textit{Multimedia Learning} (3rd ed.). Cambridge: Cambridge University Press. DOI: 10.1017/9781316941355.

    \item \hypertarget{ref-nation2001}{}Nation, I. S. P. (2001). \textit{Learning Vocabulary in Another Language}. Cambridge: Cambridge University Press. DOI: 10.1017/CBO9781139524759.

    \item \hypertarget{ref-parmaxi2020}{}Parmaxi, A. (2020). Augmented reality in language learning: A state-of-the-art review of 2014--2019. \textit{Journal of Computer Assisted Learning}. DOI: 10.1111/jcal.12486.

    \item \hypertarget{ref-puren1988}{}Puren, C. (1988). \textit{Histoire des méthodologies de l'enseignement des langues}. Paris: Clé International.

    \item \hypertarget{ref-schmitt2010}{}Schmitt, N. (2010). \textit{Researching Vocabulary: A Vocabulary Research Manual}. Basingstoke: Palgrave Macmillan. DOI: 10.1057/9780230293977.

    \item \hypertarget{ref-schorr2024}{}Schorr, I., Plecher, D. A., Eichhorn, C., \& Klinker, G. (2024). Foreign language learning using augmented reality environments: A systematic review. \textit{Frontiers in Virtual Reality}, 5. DOI: 10.3389/frvir.2024.1288824.

    \item \hypertarget{ref-webb2008}{}Webb, S. (2008). The effects of context on incidental vocabulary learning. \textit{Reading in a Foreign Language}, 20(2), 232--245.
\end{itemize}

\end{document}